\documentclass{article}
\usepackage{iclr2027_conference,times}
\usepackage[T1]{fontenc}
\usepackage[utf8]{inputenc}
\usepackage{amsmath,amssymb,mathtools}
\usepackage{graphicx,booktabs,array,multirow}
\usepackage{microtype}
\usepackage{placeins}
\usepackage{xcolor}
\usepackage[hypertexnames=false]{hyperref}
\usepackage{url}

\hypersetup{hidelinks,pdfauthor={Rémi Al Ajroudi, Oumayma Bounou, Frederike Dümbgen},pdftitle={From Representation Learning to Reshaping Latent Geometry in World Models}}
\graphicspath{{figures/}{./}}

\newcommand{\secref}[1]{Section~\ref{#1}}
\newcommand{\appref}[1]{Appendix~\ref{#1}}
\newcommand{\figref}[1]{Figure~\ref{#1}}
\newcommand{\tabref}[1]{Table~\ref{#1}}

\newcommand{\rev}[1]{#1}
\newenvironment{revblock}{}{}

\title{From Representation Learning to Reshaping Latent Geometry in World Models}
\author{Rémi Al Ajroudi$^{1}$ \quad Oumayma Bounou$^{2}$ \quad Frederike Dümbgen$^{1}$\\
\normalfont $^{1}$Carnegie Mellon University \quad $^{2}$New York University}
\iclrfinalcopy

\begin{document}
\maketitle

\fancyhead{}

\begin{abstract}
    Latent world models encode high-dimensional observations into compact representations, where the dynamics can be learned and used for planning.
    Their representation quality is typically evaluated based on few-step prediction accuracy, while goal-conditioned planning aims to minimize the distance between long-term predictions and an encoded goal. 
    In this work, we show that without proper supervision, the representation's \textit{metric consistency} is poor, meaning that latent distances do not align well with the optimal cost of reaching the goal. We then reshape latent geometry using these costs and generalize the method through temporal ordering within recorded trajectories.
    Next, we show that geometry reshaping does not require extensive visual representation learning. We introduce an inexpensive test for representation sufficiency, based on the recovery of task-relevant state variables. We show empirically that \rev{this test is an early indicator that adaptation in latent space may be worthwhile}. After two epochs of visual training in TwoRoom\rev{, a checkpoint fixed in advance,} the representation already \rev{passes our sufficiency test}, but CEM planning success is only 11\%. Freezing the encoder and continuing training in latent space raises success to 88\% with proportional task-distance supervision and \rev{90\%} with temporal ordering, compared with 27\% using the base objective. Continued expensive visual training without reshaping plateaus at 37\%.
\end{abstract}

\section{Introduction}
\label{sec:introduction}

Latent world models encode high-dimensional visual observations into compact representations and predict how these representations evolve under actions
\citep{hafner2019planet,hafner2020dreamer,hansen2022tdmpc,sobal2025learning,zhou2025dinowm,maes2026leworldmodel}. When planning with these models, candidate action sequences are rolled out using the learned dynamics and ranked using the Euclidean distance between the predicted terminal latent state and an encoded goal~\citep{zhou2025dinowm,maes2026leworldmodel}.
The latent representation therefore serves two roles: it provides a compressed state for the dynamics model, and its geometry is used to compare imagined outcomes. \rev{Because the planning objective can be changed at deployment time, such models can produce new behaviors without training a new policy for each task, which makes them promising for many applications.}

Standard world-model training typically optimizes one-step latent prediction accuracy, but does not explicitly supervise the latent geometry. %
Consequently, distances in latent space may fail to reflect distances in task space, leading to poor planner performance. %
For example, in the TwoRoom environment, two states that are close in task space but separated by a wall may have a small distance in latent space even though reaching one from the other requires a long path around the wall. %

To formalize this observation, we introduce the notion of \textit{metric consistency}: a latent embedding is metrically consistent if pairwise Euclidean distances in the latent space preserve the ranking induced by optimal task distances, defined as the minimum costs of feasible trajectories between states. For goal-conditioned planning, this means that candidate outcomes closer to the goal in task space are also ranked accordingly in latent space. We first show that without appropriate supervision, latent representations exhibit poor metric consistency.
We then provide two alternative regularizations to shape the latent geometry and improve metric consistency. When optimal task distances are available, we encourage latent distances to be proportional to them, providing a strong supervisory signal for metric consistency. We generalize this reshaping through temporal ordering within recorded trajectories, which encourages the latent distance to a trajectory endpoint to decrease over time. Importantly, we show that latent reshaping can be performed either by retraining the visual encoder or by introducing a lightweight latent adapter while freezing the upstream visual features, with the latter being significantly cheaper.

Given the effectiveness of our latent reshaping for planner performance, we next ask whether \rev{latent reshaping is already effective} once task-relevant information is encoded. Intuitively, if task-relevant information is already encoded, further visual training may be unnecessary, and reshaping latent geometry could be enough to make this information accessible to the planner and thus improve planning success. To this end, we study \textit{representation sufficiency}, the ability to recover selected task-relevant state variables from individual representations with a fixed-capacity nonlinear probe. We show that the representation sufficiency \rev{test is an early indicator that freezing the visual encoder and adapting in latent space may be worthwhile}. %

While our framework and diagnostic tools are general, we empirically evaluate them using LeWorldModel \citep{maes2026leworldmodel} on the long-range TwoRoom navigation benchmark, using $A^*$ shortest paths as privileged supervision and agent position as the task-relevant state variable. After two epochs of visual training, agent position is recoverable with sub-pixel error, but planning success is only 11\%.
We then freeze the encoder, train the predictor for 2,000 updates, and jointly train the adapter and predictor for 20,000 updates. Mean planning success across three training seeds reaches 27.4\% with the base objective, 88.1\% with proportional task-distance supervision, and \rev{89.6\% with temporal ordering trained on recorded trajectories only, without $A^*$ paths. The same objective also improves planning on the Cube benchmark, a robotic manipulation task: from a 14.8\% to a 36.2\% success rate.}

Our work is related to prior methods that shape latent spaces via temporal straightening \citep{wang2026straightening} or by fitting goal-conditioned value functions and quasimetrics \citep{ma2023vip,wang2023qrl,destrade2026value}. \rev{Straightening constrains only consecutive steps.} We supervise the distances used to rank world-model predictions against a goal. A lightweight adapter reshapes these distances while keeping the visual encoder and the planner's Euclidean scoring rule fixed. %

To summarize, our contributions are:
\begin{itemize}
    \item We quantify agreement between latent and task distances using \textit{metric consistency}, and evaluate two objectives to improve it: proportional task-distance supervision and temporal ordering. %
    \item We show that improving \textit{metric consistency} substantially improves planning success, particularly for long-range tasks.
    \item We show empirically that \textit{representation sufficiency} \rev{is an early indicator that adaptation may be worthwhile}: task-relevant state can become recoverable early in \rev{expensive visual} training, \rev{after} which metric consistency can be improved purely through substantially cheaper latent-space adaptation. %
\end{itemize}

\section{Related Work}
\label{sec:related}

\paragraph{World models and action search.}
PlaNet \citep{hafner2019planet} plans online with CEM by maximizing predicted rewards, while Dreamer \citep{hafner2020dreamer} learns an actor-critic from imagined trajectories and TD-MPC2 \citep{hansen2024tdmpc2} combines predicted rewards with a learned terminal $Q$-value. These methods therefore select actions through reward or value estimates rather than distances between learned
representations.

We instead build on the world-model architectures DINO-WM \citep{zhou2025dinowm} and
LeWorldModel \citep{maes2026leworldmodel}, where candidates are scored by their latent distance to an encoded goal. DINO-WM learns dynamics over frozen pretrained features, whereas LeWorldModel jointly learns its visual representation and predictor using prediction and a SIGReg regularizer \citep{balestriero2025lejepa}. This feature-prediction approach is also related to I-JEPA and V-JEPA \citep{assran2023ijepa,bardes2024vjepa}.

\citet{terver2026success} systematically study the design choices that make such models effective for planning. They find CEM with an $L_2$ cost to perform best overall and observe that accurate long-horizon rollouts do not necessarily yield successful planning. We complement this analysis by studying how metric consistency affects planning success.

\citet{parthasarathy2025gap} identify distribution shift induced by gradient-based planning as a source of world-model prediction error and fine-tune the model on planner-generated and adversarial trajectories. Their intervention targets prediction along planned trajectories,
whereas ours targets the metric used to rank predicted outcomes.

\paragraph{Learning latent geometry.}

Several methods explicitly shape latent geometry to improve planning. Temporal straightening encourages alignment of consecutive latent displacements and improves gradient-based planning in the settings studied by \citet{wang2026straightening}. Value-Implicit Pre-training (VIP) learns a visual embedding in which the negative Euclidean distance between an observation and a goal image represents a goal-conditioned value function \citep{ma2023vip}. Quasimetric reinforcement learning uses the structure of optimal goal-conditioned values to learn task distances \citep{wang2023qrl}. \citet{destrade2026value} similarly train JEPA representations so that a distance or quasi-distance between state embeddings approximates the negative goal-conditioned value. Our objectives use direct distance regression or temporal-ordering supervision rather than Bellman or expectile-based value fitting. %
Complementary to the above methods, we also investigate how early visual representations can support subsequent geometry adaptation with a frozen encoder and introduce \rev{an empirically tested early indicator that such adaptation may be worthwhile}.

\section{Reshaping Latent Geometry}
\label{sec:geometry}
\label{sec:method}

\subsection{World models and latent planning}
\label{sec:latent_planning}

Let $o_t \in \mathcal{O}$ be a visual observation and $a_t \in \mathcal{A}$ an action. The encoder $f_\theta$ maps each observation $o_t$ to a latent representation:
\begin{equation}
    z_t = f_\theta(o_t). %
\end{equation}

Let $h \ge 1$ denote the maximum context length. The predictor $F_\psi$ takes up to the $h$ most recent available latent representations and the corresponding actions and predicts the next latent representation:
\begin{equation}
    {z}_{t+1}
    =
    F_\psi\big(
    z_{t-h+1:t},
    a_{t-h+1:t}
    \big).
\end{equation}

The encoder and predictor are jointly trained to minimize
\begin{equation}
    \mathcal{L}_{\mathrm{base}}
    :=
    \mathcal{L}_{\mathrm{pred}}
    + \rev{\lambda_{\mathrm{SIGReg}}}\,\mathcal{L}_{\mathrm{SIGReg}},
\end{equation}
where $\mathcal{L}_{\mathrm{pred}}$ is the latent prediction loss and $\mathcal{L}_{\mathrm{SIGReg}}$ is the Sketched Isotropic Gaussian Regularization term, which encourages an isotropic Gaussian distribution of representations \citep{balestriero2025lejepa}\rev{, and $\lambda_{\mathrm{SIGReg}}$ weights this regularization}.
We use mean-squared error for one-step latent prediction from encoded observation histories.

We use these learned dynamics for goal-conditioned planning. Given a goal observation $o_g$, the planner searches for an action sequence $\mathbf{a}=(a_t,\ldots,a_{t+H-1})$. The predictor is rolled out autoregressively over the candidate sequence to obtain a predicted terminal latent $z_{t+H}$. Candidate sequences are evaluated using the distance of the terminal to the latent goal. In other words, we solve the latent-space optimal control problem
\begin{equation}
\begin{aligned}
\min_{\mathbf{a}} & \,\,
\|
z_{t+H}-z_g
\|_2^2, \\
\text{s.t.}\,\, &
z_{k+1} = F_\psi(z_{t:k}, a_{t:k}), \quad k=t,\ldots,t+H-1, \\
& z_t = f_\theta(o_t), \\
& z_g = f_\theta(o_g).
\label{eq:opt_control}
\end{aligned}
\end{equation}
Here, $F_\psi$ uses at most the $h$ most recent available latent states and actions.%

\subsection{Metric consistency}
\label{sec:metric_consistency}

We define \textit{metric consistency} as agreement between latent distances and optimal task distances when ranking states relative to a goal.
Let $d^\star_{ig}$ denote the minimum cost of a feasible trajectory from state $s_i$ to goal $s_g$.
For a representation $r$, let $\ell_{ij}=\|r(o_i)-r(o_j)\|_2$.
Each comparison $(i,j,g)\in\mathcal{C}$ ranks two states relative to the same goal, with $d^\star_{ig}\neq d^\star_{jg}$.
We measure metric-consistency error as
\begin{equation}
    \epsilon_{\mathrm{MC}}(r)
    =
    \frac{1}{|\mathcal{C}|}
    \sum_{(i,j,g)\in\mathcal{C}}
    \mathbf{1}\!\left[
        \bigl(\ell_{ig}-\ell_{jg}\bigr)
        \bigl(d^\star_{ig}-d^\star_{jg}\bigr) \leq 0
    \right],
    \label{eq:ranking_error}
\end{equation}
Zero error indicates perfect agreement, while random ordering gives an
expected error of $0.5$. \rev{Such pairwise ranking errors are a common measure of ordinal agreement in rank correlation~\citep{kendall1938} and learning to rank~\citep{joachims2002}.}

\subsection{Reshaping parameterizations}
\label{sec:parameterizations}
\label{sec:adapter}

We aim to improve metric consistency by fine-tuning the model using geometric losses added to $\mathcal{L}_{\mathrm{base}}$ that encourage metric consistency:
\begin{equation}
\mathcal{L}_{\mathrm{base}}+ \lambda_i \mathcal{L}_{i}
\end{equation}
where $\lambda_i$ and $\mathcal{L}_i$ are the relative weights and geometric losses with $i$ in $\{\mathrm{s},\mathrm{geo},\mathrm{order}\}$.
The representation could be trained either by updating the visual encoder or by training a latent adapter over frozen visual features.
We focus on the adapter, which allows subsequent training to operate entirely in latent space using cached representations.

In adapter-based reshaping, the visual backbone and original projection head are frozen. A residual latent adapter transforms their outputs:
\begin{equation}
    y_t = A_\phi(z_t).
    \label{eq:adapter}
\end{equation}
We apply $A_\phi$ to the current encoded observation and to the goal, so that prediction and planning operate in the same adapted space. In this formulation, we evaluate all losses, including the base loss, on the adapted representations.

We freeze the visual encoder and jointly train the adapter and predictor. Importantly, we can choose $\phi$ to be significantly smaller than $\theta$\rev{, which makes adapter training inexpensive}.

Next, we study different objectives to improve metric consistency by aligning latent-distance ordering with the optimal cost of reaching one state from another. We first review temporal straightening, and then introduce the proportional shortest-path objective and the temporal-ordering objective. For simplicity, \rev{we write $\mathcal{L}_{\mathrm{s}}$ and $\mathcal{L}_{\mathrm{geo}}$ in terms of $z_t$, which becomes $y_t$ when a latent adapter is used}.

\subsubsection{Temporal straightening}

Temporal straightening aligns consecutive latent displacement directions. For $v_t = z_{t+1} - z_t$, the objective is \begin{equation} 
\mathcal{L}_{\mathrm{s}} = -\mathbb{E}_t\left[ \frac{v_t^\top v_{t+1}} {\|v_t\|_2 \|v_{t+1}\|_2} \right]. 
\end{equation}

This objective encourages locally straight trajectories in latent space, and has been shown to improve the performance of latent-space gradient-based planners \citep{wang2026straightening}. However, as we will show, \rev{it improves planning on the considered long-range task far less than the two objectives below}. %
 
\subsubsection{Proportional task-distance supervision}
\label{sec:proportional}

For a batch $\mathcal{B}$ of state pairs, let $d^\star_{ij}$
denote the optimal distance between states $i$ and $j$.
For each batch, we fit the scale $\alpha_{\mathcal{B}}$
by least squares so that
$\ell_{ij} \approx \alpha_{\mathcal{B}} d^\star_{ij}$:
\begin{equation}
    \alpha_{\mathcal{B}}
    =
    \frac{
        \sum_{(i,j)\in\mathcal{B}} \ell_{ij} d^\star_{ij}
    }{
        \sum_{(i,j)\in\mathcal{B}} (d^\star_{ij})^2
    }.
    \label{eq:batch_scale}
\end{equation}

The geometric loss is defined as %
\begin{equation}
    \mathcal{L}_{\mathrm{geo}}
    =
    \frac{1}{|\mathcal{B}|}
    \sum_{(i,j)\in\mathcal{B}}
    h_1\!\left(\ell_{ij}-\alpha_{\mathcal{B}}d^\star_{ij}\right),
    \label{eq:geometry_loss}
\end{equation}
where $h_1$ is the Huber loss with threshold one.
The derivation of the optimal scale and definition of the Huber loss are provided in Appendix~\ref{app:objectives}.

Proportional distances preserve the ordering induced by shortest-path distances, so minimizing $\mathcal{L}_{\mathrm{geo}}$ encourages metric consistency. Note that all-zero representations also yield $\alpha_{\mathcal{B}}=0$ and $\mathcal{L}_{\mathrm{geo}}=0$, but $\mathcal{L}_\mathrm{SIGReg}$ prevents this collapse.

\subsubsection{Temporal ordering}
\label{sec:alternative_methods}

Temporal ordering uses the order of states within recorded trajectories as an alternative source of geometric supervision. This assumes that later states tend to be closer to the trajectory endpoint. \rev{The trajectories need not be optimal, only mostly goal-directed.}

\rev{To incentivize the ordinal agreement, we adopt a loss similar to the one introduced in RankNet~\citep{burges2005learning}.}
Let $z_i=f_\theta(o_i)$ denote the frozen representation before adaptation and $y_i=A_\phi(z_i)$ its adapted representation. %
For a recorded trajectory window ending at timestep $G$, we define
\begin{equation}
    d_i = \|y_i-y_G\|_2,
    \qquad
    \rho = \sqrt{\mathbb{E}_{i<G}[d_i^2]}.
\end{equation}
We normalize the distance difference $d_j-d_i$ by $\rho$, the root-mean-square distance to the endpoint over the window. Unlike the start-to-end distance alone, $\rho$ also accounts for intermediate states that may lie farther from the endpoint.

For $i<j<G$, we encourage states to be increasingly close to the endpoint, so that $d_j<d_i$.
For a batch $\mathcal{B}$ of such windows, the temporal-ordering term is
\begin{equation}
    \ell_{\mathrm{order}}(\mathcal{B})
    =
    \sqrt{
        \mathbb{E}_{w\in\mathcal{B},\,i<j<G_w}
        \left[
            \operatorname{softplus}
            \left(\frac{d_j-d_i}{\rho}\right)^2
        \right]
    },
\end{equation}
where $\operatorname{softplus}(x)=\log(1+\exp(x))$.
Distances and normalization are computed within each window $w$.
This smooth penalty penalizes ordering violations and encourages separation between states at similar distances from the endpoint. The root-mean-square aggregation gives greater weight to comparisons with larger penalties.
\rev{Unless stated otherwise, each window contributes one comparison: two states $i<j$ and the last state of the window as $G$, at least $15$ predictor steps after $i$; $\rho$ is then computed over these two states (Appendix~\ref{app:ordering_sampling}).}

\subsection{Representation Sufficiency}
\label{sec:stopping}

We investigate whether geometric supervision can improve planning once task-relevant state variables are recoverable. Therefore, we seek \rev{an early indicator that freezing the encoder and training the adapter and predictor in latent space may be worthwhile}.
Let $s\in\mathcal{S}$ denote selected task-relevant state
variables. For each representation $r$, we fit a
representation-specific MLP probe $q_{\eta_r}$ on a training split,
and measure held-out recovery error:
\begin{equation}
    \epsilon_{\mathrm{probe}}(r)
    =
    \operatorname*{median}_{(o,s)\in\mathcal{D}_{\mathrm{test}}}
    \left\|q_{\eta_r}\!(r(o))-s\right\|_2.
    \label{eq:probe_error}
\end{equation}
We call a representation \emph{sufficient} for the chosen variables, probe family, and data distribution when this error falls below a task-specific threshold. \rev{Passing this test shows that the selected variables are encoded, but failing it does not show that they are absent}, as the probe is not guaranteed to recover the information encoded in the representation.

\begin{figure}[t]
    \begin{minipage}[t]{0.482\linewidth}
        \centering
        \includegraphics[width=\linewidth]{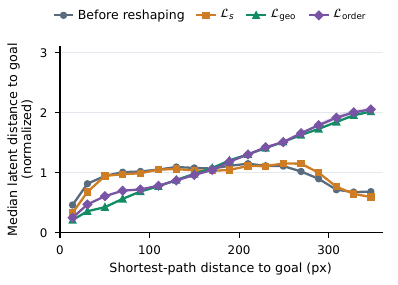}
        \caption{\textbf{Distance correlation study.} We plot latent distances before reshaping and after 10,000 adapter and predictor updates with $\mathcal{L}_s$, $\mathcal{L}_{\mathrm{geo}}$, or $\mathcal{L}_{\mathrm{order}}$ in TwoRoom. Each point shows the median distance within a shortest-path distance bin, divided by the model's median over all state--goal pairs. Adapted curves show means across three training seeds; bands show the minimum--maximum range.}
        \label{fig:latent_geometry_before_after}
    \end{minipage}\hfill
    \begin{minipage}[t]{0.482\linewidth}
        \centering
        \includegraphics[width=\linewidth]{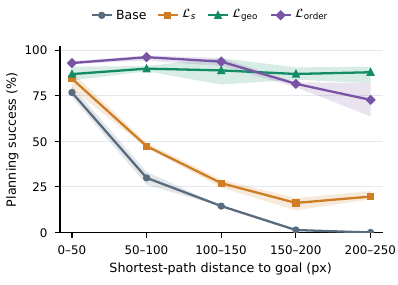}
        \caption{\textbf{Planning success study.} We plot planning success versus shortest-path distance from start to goal in TwoRoom. All methods use the same epoch-2 visual checkpoint and training budget. Base uses $\mathcal{L}_{\mathrm{base}}$; the other methods add $\mathcal{L}_s$, $\mathcal{L}_{\mathrm{geo}}$, or $\mathcal{L}_{\mathrm{order}}$. Lines show means across three training seeds, and shaded bands show the minimum--maximum range. All methods are evaluated on the same $300$ tasks.}
        \label{fig:objectives}
    \end{minipage}
\end{figure}

\section{Experimental results}
\label{sec:setup}

We use LeWorldModel with $192$-dimensional latent representations.
The long-range TwoRoom benchmark uses $300$ fixed start--goal pairs, with goals taken $75$ primitive actions after the start along recorded trajectories.
A trial succeeds if the agent comes within $3$ pixels of the goal within $150$ primitive actions.
We solve the planning problem using either CEM \citep{rubinstein1999cem} or Adam \citep{kingma2014adam}. CEM uses $300$ candidates,
$30$ elites, and ten iterations.
In TwoRoom, each planned action $a_k$ concatenates five consecutive primitive actions.
The predictor estimates the latent state after this five-action block.
With $H=5$, each candidate plan therefore contains $25$ primitive actions.
We execute the selected sequence, then encode the new observation and replan.

\rev{The adapter $A_\phi$ is a two-hidden-layer MLP whose output $y_t$ has the same size as $z_t$. All parameters are summarized in \tabref{tab:adaptation_config} in the Appendix. We use $\lambda_{\mathrm{s}}=1$, $\lambda_{\mathrm{geo}}=3$, and $\lambda_{\mathrm{order}}=3$. The SIGReg weight $\lambda_{\mathrm{SIGReg}}=0.09$ is taken unchanged from LeWorldModel~\citep{maes2026leworldmodel}. The weights of the geometric terms and straightening were selected through a small grid search; \appref{app:weights} reports the sensitivity to these weights.}

\subsection{Metric consistency improves planning performance}

We compare four methods for latent reshaping: using only $\mathcal{L}_{\mathrm{base}}$ as the objective, or one of the three losses introduced in Section~\ref{sec:adapter}.
All four methods start from the same model after two epochs of
visual training. We freeze the encoder and train the predictor for
$2{,}000$ updates, then jointly train the adapter and predictor for
$20{,}000$ updates. During joint training, Base uses $\mathcal{L}_{\mathrm{base}}$ only; the other methods add to that objective either $\mathcal{L}_s$,
$\mathcal{L}_{\mathrm{geo}}$, or $\mathcal{L}_{\mathrm{order}}$, respectively.
We repeat these two stages with three training seeds, keeping the
visual checkpoint and evaluation tasks fixed.
\rev{For temporal ordering and straightening, we use recorded trajectories only, without $A^*$ paths (\appref{app:ordering_sampling}).}
We evaluate latent geometry after $10{,}000$ adapter and predictor updates and planning after $20{,}000$ updates.
Appendix~\ref{app:experimental} gives the complete planning and
replication protocol.

\paragraph{Metric consistency.}
Figure~\ref{fig:latent_geometry_before_after} shows how fine-tuning aligns latent and task-space distances. Before reshaping, we observe no clear correlation between the two, especially at large distances, indicating low metric consistency. After latent reshaping, the distances are strongly correlated, both for proportional task-distance supervision and for temporal ordering.

\begin{figure}[t]
    \centering
    \includegraphics[width=\linewidth]{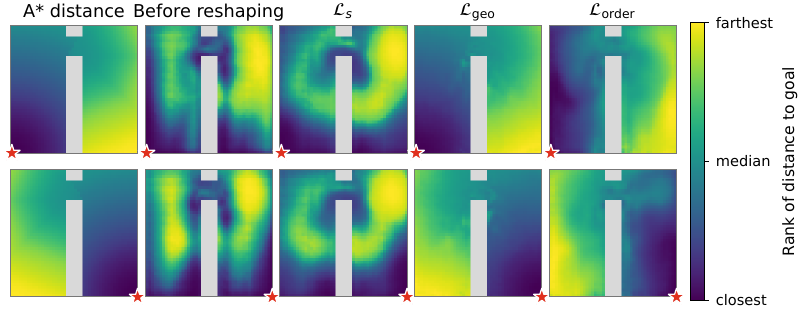}
    \caption{\textbf{Latent-distance visualization in 2D.} We plot the distances to two goals in TwoRoom before and after latent reshaping. Stars mark the goals. Colors rank states by distance to the goal, using shortest-path distance in the first column and latent distance in the remaining columns\rev{: before reshaping, then after reshaping with $\mathcal{L}_{\mathrm{s}}$, $\mathcal{L}_{\mathrm{geo}}$ or $\mathcal{L}_{\mathrm{order}}$}. Adapted maps average these ranks over three training seeds after 10,000 updates.}
    \label{fig:latent_maps}
\end{figure}

For a more qualitative evaluation of distance alignment, Figure~\ref{fig:latent_maps} compares the spatial ordering induced by latent distances with shortest-path ordering for two goals. Before reshaping, latent distances vary irregularly across the environment and poorly reflect the paths through the doorway. Both $\mathcal{L}_{\mathrm{geo}}$ and $\mathcal{L}_{\mathrm{order}}$ produce spatial orderings that more closely resemble the shortest-path reference.

\begin{figure}[t]
    \centering
    \includegraphics[width=3.7in]{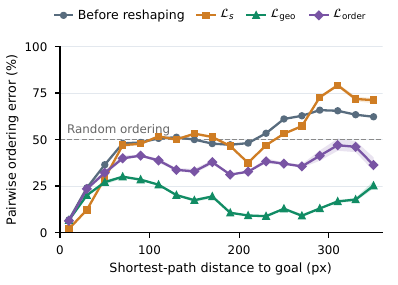}
    \caption{\textbf{Metric consistency study.} Pairwise ordering error before and after 10,000 adaptation updates in TwoRoom. Lower values indicate closer agreement with shortest-path ordering; $50\%$ corresponds to random ordering. Adapted curves show means across three training seeds, with minimum--maximum bands.}
    \label{fig:ordering_error_reshaping}
\end{figure}

As a final evaluation of metric consistency, Figure~\ref{fig:ordering_error_reshaping} quantifies this improvement using the pairwise ordering error introduced in~\eqref{eq:ranking_error}. At longer distances, the original representation gives errors around or above the $50\%$ random-ordering level. Proportional task-distance supervision and temporal ordering reduce these errors, with $\mathcal{L}_{\mathrm{geo}}$ achieving lower errors than $\mathcal{L}_{\mathrm{order}}$ over most distances. Temporal straightening alone does not improve long-range ordering.

\paragraph{Planning performance.}
Next, we study how planner performance compares for the four reshaping methods.
Figure~\ref{fig:objectives} shows planning success as a function of
shortest-path distance from start to goal. Across the $300$ tasks,
mean success is $27.4\%$ for Base, \rev{$41.1\%$} with straightening,
$88.1\%$ with shortest-path geometry, and \rev{$89.6\%$} with temporal
ordering.
The differences are most pronounced at long distances. Base and
straightening fall below $20\%$ mean success in both bins beyond
$150$\,px, while proportional task-distance supervision and temporal ordering maintain mean success above \rev{$70\%$} in every bin.
We show in Appendix~\ref{app:planners} that the improvement also holds with Adam, where proportional task-distance supervision raises mean planning success from $28.4\%$ to $76.6\%$ \rev{and temporal ordering to $81.2\%$} using the same checkpoints. \rev{With Adam, straightening reaches $58.3\%$, consistent with \citet{wang2026straightening}, but stays $22.9$ points below temporal ordering.}

\begin{revblock}
\paragraph{Temporal ordering does not need $A^*$ paths.}
Trained on recorded trajectories only, without $A^*$ paths, temporal ordering reaches $89.6\%$ success rate. Straightening, trained on $A^*$ paths, reaches $42.4\%$ when applied locally as in \citet{wang2026straightening}, and $75.6\%$ when applied over the whole trajectory, still below temporal ordering trained on recorded trajectories alone (\appref{app:data_ablation}).
\end{revblock}

\begin{revblock}
\paragraph{Sensitivity to the evaluation protocol.}
For further ablation, we show in Appendices~\ref{app:new_protocol} and~\ref{app:protocol_ablation} that the gain holds across varying action budgets, success radii, and on a second set of $300$ tasks.
\end{revblock}

\begin{figure}[t]
    \centering
    \includegraphics[width=\linewidth]{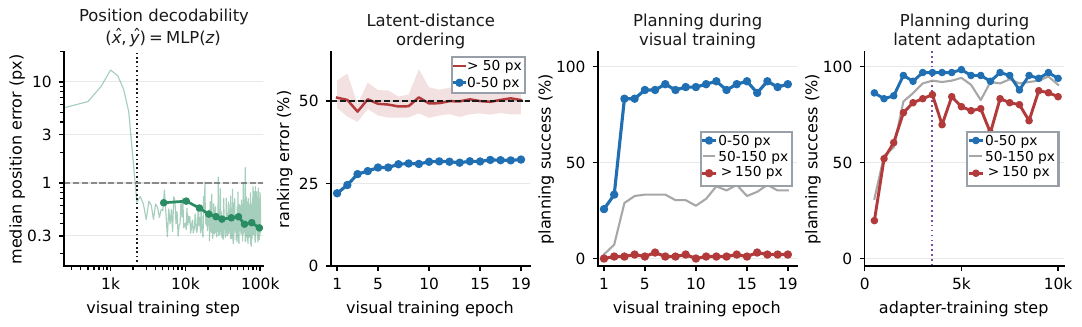}
    a \hspace{3.2cm} b \hspace{3.2cm} c \hspace{3.2cm} d 

    \vspace{-0.8em}
    \caption{
        \textbf{State recovery and planning geometry develop at different
        rates.} Left to right: position-probe error;
        latent-versus-task ranking error; planning during visual
        training; and planning during adaptation from the frozen
        epoch-2 encoder. Distance bands use grid-based
        $\mathrm{A}^{*}$ distances. %
        Planning success rates are measured over $300$ tasks. %
        Panel (d) shows a separate single-seed adaptation run without the initial predictor-only stage. Shading in (b) shows the range across distance bands.
    }
    \label{fig:training}
\end{figure}

\begin{revblock}
\paragraph{Other environments.}
On the Cube benchmark, temporal ordering trained on recorded trajectories only, with the published LeWorldModel encoder, raises success rates from $14.8\%$ to $36.2\%$ within $4$\,cm of the target position (\appref{app:other_envs}). On the PushT benchmark, we have not observed an improvement so far; we discuss this further in \secref{sec:limitations}.
\end{revblock}

\subsection{Early sufficiency enables latent-only reshaping}
\label{sec:early_sufficiency}
\label{sec:matched_ablation}

We next ask how early \rev{in visual training latent reshaping becomes effective}.
\rev{In TwoRoom, $s=(x,y)$ is the agent position, and the sufficiency test requires a sub-pixel median position error.}
Figure~\ref{fig:training}a shows that representation sufficiency is reached after $2{,}250$ visual training updates, when median position-probe error first falls below one pixel.
Figure~\ref{fig:training}b shows that ordering is more accurate near the goal than at longer distances.
We see in Figure~\ref{fig:training}c that planning improves slowly without latent reshaping: success
is $6.7\%$, $11.0\%$, and $32.0\%$ at epochs 1, 2, and 3,
respectively, then remains in the $32$--$39\%$ range through epoch
19 and ends at $37.0\%$. For completeness, Figure~\ref{fig:training}d reports planning during latent reshaping with proportional task-distance supervision, starting from the frozen epoch-2 encoder. Its horizontal axis counts adapter and predictor updates after freezing.
We use the epoch-2 checkpoint, \rev{fixed in advance,} which already \rev{passes the representation sufficiency test}.

\begin{figure}[t]
    \centering
    \includegraphics[width=\linewidth]{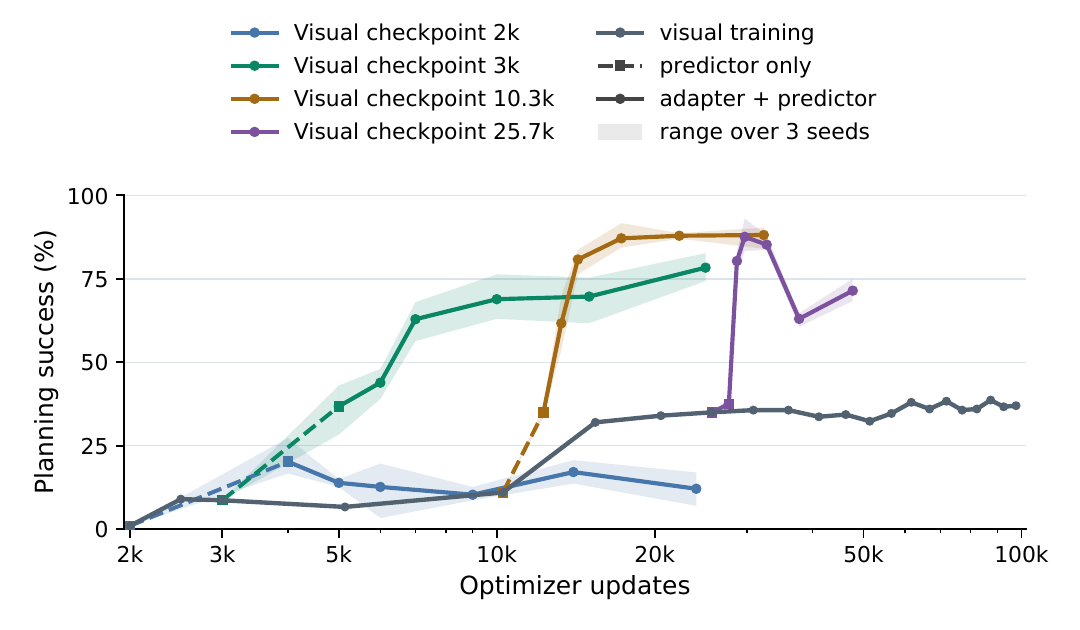}
    \caption{\textbf{Effectiveness of geometric reshaping with increasing amounts of visual training.} We use $\mathcal{L}_{\mathrm{geo}}$ in addition to the base cost for training. Colors identify four visual training checkpoints. The gray curve shows \rev{visual training; dashed segments show predictor-only training and solid segments show joint adapter and predictor training. After freezing, lines show} means across three independent training seeds, with minimum--maximum bands. All evaluations use the same 300 tasks.}
    \label{fig:abc_geo}
\end{figure}

Finally, Figure~\ref{fig:abc_geo} shows how the duration of visual training affects planning after latent reshaping.
Each visual checkpoint receives $2{,}000$ predictor-only updates followed by $20{,}000$ adapter and predictor updates.
With proportional task-distance supervision, mean planning success rises from $12.1\%$ to $78.3\%$ when visual training increases from $2{,}000$ to $3{,}000$ updates.
Over the same interval, agent-position probe error falls below one pixel (\rev{see \tabref{tab:checkpoints} in the Appendix}). 
Starting from the epoch-2 checkpoint, the same procedure reaches $88.1\%$.
\rev{\appref{app:stopping} reports all eight visual checkpoints we adapted and repeats this test with two visual encoders trained from scratch. Across these checkpoints, crossing $1$\,px indicates that adaptation may be worthwhile but does not guarantee a good result.}

With the same adaptation budget, temporal straightening reaches at most $42.1\%$ mean planning success across these four visual checkpoints (Appendix~\ref{app:abc_routes}).

\begin{revblock}
\paragraph{Computational cost.}
On one RTX 5090 GPU, visual training to epoch~2 followed by temporal ordering takes $53$ minutes end-to-end and reaches $88$--$90\%$ success rates, against $33$--$35\%$ after $3$\,h $49$\,min of continued visual training: our pipeline is about $4.3$ times cheaper. These numbers come from two encoders trained from scratch. Stopping visual training instead at the first checkpoint below $1$\,px takes $20$ minutes and reaches $53$--$76\%$. The adaptation itself takes about $6.5$ minutes, and one probe measurement takes only $2.1$\,s. Details of the timing studies are provided in \appref{app:compute}.
\end{revblock}

\section{\texorpdfstring{\rev{Discussion and Limitations}}{Discussion and Limitations}}
\label{sec:limitations}

Our experiments focus on TwoRoom \rev{and Cube} with LeWorldModel\rev{. In TwoRoom, shortest-path supervision uses the map; temporal ordering does not need it (\appref{app:data_ablation})}. Representation sufficiency is evaluated through agent-position recovery. \rev{The sufficiency test currently requires privileged information in the form of task-relevant state variables. Investigating weaker tests for settings where such information is difficult to obtain is left for future work. A promising direction, inspired by the geometry supervision, could be to measure the ability to predict temporal order.}
Further experiments should assess \rev{the sufficiency test} across environments.

\begin{revblock}
On PushT, temporal ordering has not improved planning so far. A likely reason is that the pusher often has to reposition itself around the T and may return to a state nearly identical to an earlier one in the same window; the loss then requires two nearly identical observations to lie at different distances from the endpoint, which conflicts with mapping similar observations to similar embeddings. This remains a hypothesis.
The proposed method shows significant improvements on tasks with limited complexity. To generalize across more complex robotics tasks, such as pick-and-place tasks or underactuated pushing tasks, we expect that additional measures may be needed for success, such as combining subtask-dependent reshaping with higher-level, contact-dependent plans.
\end{revblock}

\section{Conclusion}
\label{sec:conclusion}

Representation sufficiency and metric consistency describe complementary properties of latent representations.
In TwoRoom, both proportional task-distance supervision and temporal ordering improve metric consistency and long-range planning\rev{; temporal ordering also improves planning on Cube}.
An early sufficient representation supports these improvements through latent adaptation with a frozen visual encoder.

Future work should evaluate temporal ordering and representation
sufficiency in other environments, including manipulation tasks
such as PushT\rev{, where temporal ordering does not yet improve planning}. Refining \rev{the sufficiency test} could help
balance visual training cost and planning performance across these tasks.

\clearpage

\section*{AI Use Statement}

Generative AI tools assisted with literature identification, manuscript restructuring and \LaTeX{} formatting. All technical content was developed by the authors.

\section*{Reproducibility Statement}

\rev{The model}, adaptation objectives, and principal
evaluation protocol are described in
Sections~\ref{sec:geometry}--\ref{sec:setup}.
Appendix~\ref{app:experimental} documents planning settings,
diagnostic data, geometric sampling, and replication.
Appendix~\ref{app:objectives} provides details of the proposed objectives.

\bibliographystyle{iclr2027_conference}
\bibliography{references} %

\clearpage
\appendix

\section{Experimental Details}
\label{app:experimental}

\subsection{Model and adaptation}

The visual representation is the output of the LeWorldModel
encoder and its original projection head, with dimension
$d_z=192$.
Each rollout starts from a single encoded observation.
The predictor then incorporates its own predictions into a context of up to three latent states.

\rev{In all adapter experiments,} the visual
encoder and original projector remain frozen.
Predictor-only training updates the predictor, action encoder, and prediction head.
Joint adaptation additionally updates the latent adapter, while the visual encoder and original projection head remain frozen.
Table~\ref{tab:adaptation_config} gives the adapter architecture, optimization settings, and objective weights.
\rev{Our straightening term is the loss of \citet{wang2026straightening} up to a constant: the cosine between successive latent velocities on consecutive frames, five primitive actions apart. We apply it to $64$ windows of $8$ frames per update, drawn from the same recorded trajectories as temporal ordering, with $\lambda_s=1$. There are two differences: \citet{wang2026straightening} mostly use $\lambda=0.1$ and train the encoder with the predictor, whereas we train an adapter on a frozen encoder, as for every objective in this paper.}
Adapted next-state targets are not detached.
\rev{SIGReg acts on the adapted encoder outputs.}
For task-distance supervision, the geometric term acts on
pairs of real encoded observations and has no direct
gradient path through the predictor.

Visual training uses a random $90/10$ split of dataset windows.
For latent adaptation, we split the first $5{,}000$ episodes into $4{,}500$ training and $500$ validation episodes, using seed $3072$.

\begin{table}[htbp]
    \centering
    \small
    \begin{tabular}{lp{0.57\linewidth}}
        \toprule
        Parameter & Value \\
        \midrule
        Objective weights & $\lambda_s=1$, $\lambda_{\mathrm{geo}}=3$, $\lambda_{\mathrm{order}}=3$ \\
        SIGReg weight & $\lambda_{\mathrm{SIGReg}}=0.09$ \\
        Adapter hidden layers & Two layers of width $512$, each LayerNorm $\to$ Linear $\to$ GELU \\
        Adapter output & $192$ dimensions; residual scale $0.1$ \\
        Adapter initialization & Final linear layer initialized to zero \\
        Optimizer & AdamW, learning rate $10^{-4}$, weight decay $10^{-3}$ \\
        Prediction batch & $64$ windows of $8$ frames \\
        Ordering batch & \leavevmode\rev{$8$ windows, one triple each} \\
        Ordering sampling & \leavevmode\rev{Two states $2$--$14$ predictor steps apart; goal at the window end, at least $15$ steps after the first} \\
        Ordering comparisons & \leavevmode\rev{One pair per window} \\
        Ordering normalization & Numerical floor for $\rho^2$; gradients pass through $\rho$ (Appendix~\ref{app:ordering_sampling}) \\
        \bottomrule
    \end{tabular}
    \caption{Latent-adaptation settings. Probe fitting and evaluation-task selection are described in Appendices~\ref{app:diagnostics} and~\ref{app:planning}.}
    \label{tab:adaptation_config}
\end{table}

\subsection{Planning protocol}
\label{app:planning}

TwoRoom is a visual navigation environment with two rooms
connected by a doorway. The agent must reach a target
position specified by a goal image, passing through the
doorway when necessary. We count a trial as successful when
the agent comes within $3$ pixels of the target within
$150$ environment actions. This tolerance is tighter than
the environment's default of $16$ pixels and requires
precise goal reaching. All compared methods use the same
success criterion and evaluation tasks.

We select one start--goal pair per episode from $300$ episodes with indices at least $8{,}000$, stratifying by shortest-path distance over approximately $0$--$250$\,px.
The same tasks are used for all methods.

Table~\ref{tab:planning_config} summarizes the long-range
TwoRoom evaluation.
Each predictor step advances the latent state by five primitive actions.
We plan over five such steps, giving a sequence of $25$ primitive actions.
The agent executes this sequence before replanning from its latest observation, within a total budget of $150$ primitive actions.

\begin{table}[h]
    \centering
    \begin{tabular}{lr}
        \toprule
        Parameter & Value \\
        \midrule
        Latent dimension & $192$ \\
        Predictor context & Up to $3$ latent states \\
        Primitive actions per model block & $5$ \\
        Planning horizon & $5$ blocks \\
        Actions executed before replanning & $25$ \\
        CEM candidates per iteration & $300$ \\
        CEM elites & $30$ \\
        CEM iterations & $10$ \\
        Returned CEM sequence & Final elite mean \\
        \rev{Goal offset} & $75$ primitive actions \\
        Trial budget & $150$ primitive actions \\
        Success radius & $3$\,px \\
        Evaluation tasks & $300$ \\
        \bottomrule
    \end{tabular}
    \caption{Long-range TwoRoom planning configuration.}
    \label{tab:planning_config}
\end{table}

Adam \citep{kingma2014adam} optimizes the same terminal
latent cost with eight parallel initializations,
$100$ updates, and learning rate $0.03$.
Including final scoring, it uses $808$ rollout evaluations,
whereas CEM uses $3{,}001$.
These counts do not equate computational cost:
Adam also performs backward passes through predicted
trajectories.

The goal offset is a separation along a recorded trajectory,
not a guarantee of shortest-path length.
Distance-resolved results instead group tasks using
$d^\star$.
Longer distance bands contain more tasks requiring passage
through the doorway, so distance and obstacle topology
are not independently controlled.

\subsection{Comparison of CEM and Adam}
\label{app:planners}

Table~\ref{tab:planners} compares CEM and Adam on the same \rev{four} models as Figure~\ref{fig:objectives}.
Both planners use the same $300$ start--goal pairs and the settings in Appendix~\ref{app:planning}.
Both benefit from geometric supervision, with CEM achieving higher success in the longer-distance bins. \rev{Straightening gains more from Adam than Base does ($+17.2$ points against $+1.0$), consistent with \citet{wang2026straightening}, while temporal ordering goes from $89.6\%$ to $81.2\%$ and stays $22.9$ points above straightening.}

\begin{table}[htbp]
    \centering
    \footnotesize
    \setlength{\tabcolsep}{2pt}
    \renewcommand{\arraystretch}{1.15}
    \begin{tabular}{lrcccccccc}
        \toprule
        & & \multicolumn{4}{c}{CEM} & \multicolumn{4}{c}{Adam} \\
        \cmidrule(lr){3-6}\cmidrule(lr){7-10}
        $d^\star$ (px) & Tasks
        & Base & $+\mathcal{L}_{\mathrm{s}}$ & $+3\mathcal{L}_{\mathrm{geo}}$ & $+3\mathcal{L}_{\mathrm{order}}$
        & Base & $+\mathcal{L}_{\mathrm{s}}$ & $+3\mathcal{L}_{\mathrm{geo}}$ & $+3\mathcal{L}_{\mathrm{order}}$ \\
        \midrule
        $[0,50)$ & 66 & \shortstack[r]{$76.8$\\[-1pt]{\scriptsize$[74.2,80.3]$}} & \shortstack[r]{$84.3$\\[-1pt]{\scriptsize$[78.8,87.9]$}} & \shortstack[r]{$86.9$\\[-1pt]{\scriptsize$[83.3,90.9]$}} & \shortstack[r]{$92.9$\\[-1pt]{\scriptsize$[92.4,93.9]$}} & \shortstack[r]{$85.4$\\[-1pt]{\scriptsize$[78.8,89.4]$}} & \shortstack[r]{$99.0$\\[-1pt]{\scriptsize$[97.0,100.0]$}} & \shortstack[r]{$97.0$\\[-1pt]{\scriptsize$[95.5,98.5]$}} & \shortstack[r]{$97.5$\\[-1pt]{\scriptsize$[95.5,98.5]$}} \\
        $[50,100)$ & 69 & \shortstack[r]{$30.0$\\[-1pt]{\scriptsize$[26.1,33.3]$}} & \shortstack[r]{$47.3$\\[-1pt]{\scriptsize$[46.4,49.3]$}} & \shortstack[r]{$89.9$\\[-1pt]{\scriptsize$[88.4,91.3]$}} & \shortstack[r]{$96.1$\\[-1pt]{\scriptsize$[94.2,97.1]$}} & \shortstack[r]{$32.9$\\[-1pt]{\scriptsize$[26.1,37.7]$}} & \shortstack[r]{$82.1$\\[-1pt]{\scriptsize$[79.7,84.1]$}} & \shortstack[r]{$82.6$\\[-1pt]{\scriptsize$[81.2,85.5]$}} & \shortstack[r]{$91.8$\\[-1pt]{\scriptsize$[89.9,92.8]$}} \\
        $[100,150)$ & 69 & \shortstack[r]{$14.5$\\[-1pt]{\scriptsize$[14.5,14.5]$}} & \shortstack[r]{$27.1$\\[-1pt]{\scriptsize$[24.6,29.0]$}} & \shortstack[r]{$88.9$\\[-1pt]{\scriptsize$[81.2,95.7]$}} & \shortstack[r]{$93.7$\\[-1pt]{\scriptsize$[91.3,95.7]$}} & \shortstack[r]{$8.2$\\[-1pt]{\scriptsize$[7.2,10.1]$}} & \shortstack[r]{$43.0$\\[-1pt]{\scriptsize$[39.1,47.8]$}} & \shortstack[r]{$75.8$\\[-1pt]{\scriptsize$[75.4,76.8]$}} & \shortstack[r]{$81.6$\\[-1pt]{\scriptsize$[78.3,87.0]$}} \\
        $[150,200)$ & 74 & \shortstack[r]{$1.4$\\[-1pt]{\scriptsize$[1.4,1.4]$}} & \shortstack[r]{$16.2$\\[-1pt]{\scriptsize$[12.2,18.9]$}} & \shortstack[r]{$86.9$\\[-1pt]{\scriptsize$[83.8,90.5]$}} & \shortstack[r]{$81.5$\\[-1pt]{\scriptsize$[79.7,82.4]$}} & \shortstack[r]{$0.5$\\[-1pt]{\scriptsize$[0.0,1.4]$}} & \shortstack[r]{$26.1$\\[-1pt]{\scriptsize$[23.0,29.7]$}} & \shortstack[r]{$59.0$\\[-1pt]{\scriptsize$[54.1,62.2]$}} & \shortstack[r]{$68.0$\\[-1pt]{\scriptsize$[60.8,73.0]$}} \\
        $[200,250)$ & 22 & \shortstack[r]{$0.0$\\[-1pt]{\scriptsize$[0.0,0.0]$}} & \shortstack[r]{$19.7$\\[-1pt]{\scriptsize$[18.2,22.7]$}} & \shortstack[r]{$87.9$\\[-1pt]{\scriptsize$[81.8,90.9]$}} & \shortstack[r]{$72.7$\\[-1pt]{\scriptsize$[63.6,81.8]$}} & \shortstack[r]{$1.5$\\[-1pt]{\scriptsize$[0.0,4.5]$}} & \shortstack[r]{$18.2$\\[-1pt]{\scriptsize$[9.1,27.3]$}} & \shortstack[r]{$57.6$\\[-1pt]{\scriptsize$[50.0,63.6]$}} & \shortstack[r]{$42.4$\\[-1pt]{\scriptsize$[31.8,54.5]$}} \\
        \midrule
        All & 300 & \shortstack[r]{$27.4$\\[-1pt]{\scriptsize$[26.0,28.3]$}} & \shortstack[r]{$41.1$\\[-1pt]{\scriptsize$[39.0,42.3]$}} & \shortstack[r]{$88.1$\\[-1pt]{\scriptsize$[84.0,90.3]$}} & \shortstack[r]{$89.6$\\[-1pt]{\scriptsize$[88.0,90.3]$}} & \shortstack[r]{$28.4$\\[-1pt]{\scriptsize$[26.3,29.7]$}} & \shortstack[r]{$58.3$\\[-1pt]{\scriptsize$[57.0,60.7]$}} & \shortstack[r]{$76.6$\\[-1pt]{\scriptsize$[74.7,78.3]$}} & \shortstack[r]{$81.2$\\[-1pt]{\scriptsize$[80.3,82.7]$}} \\
        \bottomrule
    \end{tabular}
    \caption{Planning success (\%) with CEM and Adam in TwoRoom\rev{, original task set}. Models start from the same epoch-2 visual checkpoint and receive $2{,}000$ predictor-only updates followed by $20{,}000$ adapter and predictor updates. Values are means across three training seeds; brackets show minimum--maximum ranges. \rev{Base uses $\mathcal{L}_{\mathrm{base}}$; the other columns add the given term.}}
    \label{tab:planners}
\end{table}

\subsection{State probes and ranking diagnostics}
\label{app:diagnostics}

We fit a new two-hidden-layer position probe for each representation.
The reported error is the median Euclidean coordinate error in pixels.
The probe fitted during visual training (Figure~\ref{fig:training}a) and the separate before/after adaptation probe use the settings in Table~\ref{tab:probe_config}.

\begin{table}[htbp]
    \centering
    \small
    \begin{tabular}{lp{0.29\linewidth}p{0.29\linewidth}}
        \toprule
        & During visual training & Before/after adaptation \\
        \midrule
        Hidden widths & $256$, $256$ & $256$, $256$ \\
        Activation & ReLU & GELU \\
        Optimizer & AdamW & Adam \\
        Learning rate & $3\times10^{-3}$ & $10^{-3}$ \\
        Weight decay & $10^{-4}$ & $10^{-4}$ \\
        Batch size & $1{,}024$ & $1{,}024$ \\
        Fitting budget & $1{,}500$ updates & Up to $100$ epochs; validation patience $15$ \\
        Training frames & $5{,}954$ & $30{,}000$ \\
        Validation frames & --- & $9{,}000$ \\
        Test frames & $1{,}989$ & $9{,}000$ \\
        Evaluation frequency & Every $250$ visual updates & Before and after $2{,}500$ adaptation updates \\
        \bottomrule
    \end{tabular}
    \caption{Position-probe fitting protocols. Training frames come from episodes $[0,5000)$ and test frames from $[6500,8000)$. The before/after protocol samples six frames per episode and uses episodes $[5000,6500)$ for validation. Frame samples are fixed across checkpoints.}
    \label{tab:probe_config}
\end{table}

\rev{Figure~\ref{fig:training}b uses} $24$ goals and $9{,}000$ test states, giving $216{,}000$ state--goal distances.
For each goal and each distance band, we draw $40{,}000$ pairs of states with replacement and retain comparisons whose shortest-path distances differ by more than $1$\,px.
All checkpoints use the same comparisons, and the two states in each comparison share a goal.
In Figure~\ref{fig:training}b, the red curve averages the four bands beyond $50$\,px, and the shading shows the range across these bands.

For the distance-resolved diagnostic in Figure~\ref{fig:ordering_error_reshaping}, each $20$\,px band contains up to $8{,}000$ comparisons across $16$ goals.
Each comparison uses two states relative to the same goal, with a shortest-path distance difference of $5$--$20$\,px.
There are $144{,}613$ comparisons across the $19$ bands.

Ranking comparisons can share states and goals.
Their number should therefore not be interpreted as a
number of independent Bernoulli trials.
The random-ordering reference is an expected error of
$0.5$, not a claim that every distance band is exactly
at chance.

\subsection{Shortest-path supervision}
\label{app:geometry_sampling}

The reference distance is computed with $\mathrm{A}^{*}$
on a discretized map.
It approximates continuous collision-free path length
and is not an exact continuous-space geodesic.

The pair pool is balanced across nineteen half-open
distance bands:
\[
    [0,20),[20,40),\ldots,[360,380)
    \quad\text{pixels}.
\]
Each band contains $128$ pairs, giving $2{,}432$ pairs
in the supervision pool.
An update samples four pairs from every band, producing
a $76$-pair geometry batch.
The batch-dependent scale in
Equation~\eqref{eq:batch_scale} is fitted from these pairs.

\subsection{Temporal-ordering supervision}
\label{app:ordering_sampling}

\begin{revblock}
The objective is $\mathcal{L}_{\mathrm{base}}+3\mathcal{L}_{\mathrm{order}}$, with a single term $\mathcal{L}_{\mathrm{order}}=\ell_{\mathrm{order}}(\mathcal{B})$.
Temporal ordering and straightening use trajectories recorded with the dataset's noisy expert policy: the dataset trajectories, and $4{,}000$ trajectories that we recorded with the same policy, either from a corner of one room to a corner of the other room, or between two points on opposite sides of the wall, at most $50$\,px apart and away from the doorway.
Each update draws eight windows and one triple per window: two states $i<j$, $2$ to $14$ predictor steps apart, and the last state of the window as the goal $G$, at least $15$ steps after $i$.
\end{revblock}
A pair is excluded if its squared distance in the frozen representation is at most $\varepsilon$.
Within each batch, $\varepsilon=10^{-6}m+10^{-12}$, where $m$ is the median positive squared pairwise distance in the frozen representation.
We use $\rho_w=\sqrt{\max(\mathbb{E}_{i<G}[d_i^2],\varepsilon)}$\rev{, here over the two states of the triple}.
Gradients pass through $\rho_w$.

\rev{In the nine-state versions of \tabref{tab:ordering_variants}, each window keeps nine states and all pairs $i<j<G$ are compared, with the last state as $G$. The version with $A^*$ paths computes the same loss on eight recorded windows and on eight $A^*$ paths, whose states are sampled at uniform arc-length intervals, and sums the two terms with equal weights.}

\subsection{Replication and checkpoint provenance}
\label{app:replication}

\rev{The comparisons across objectives, visual checkpoints, and planners} use three training seeds per objective and visual checkpoint. \rev{The comparison across visual checkpoints} uses Base, $\mathcal{L}_s$, and $\mathcal{L}_{\mathrm{geo}}$; $\mathcal{L}_{\mathrm{order}}$ is evaluated from the epoch-2 checkpoint.
For the planner comparison, CEM and Adam evaluate the same \rev{twelve models: three for each objective of Figure~\ref{fig:objectives}.
All twelve models} use the same epoch-2 visual encoder, $2{,}000$ predictor-only updates, and $20{,}000$ adapter and predictor updates.

Without the initial predictor-only stage, $2{,}000$ joint adapter and predictor updates yield $34.3\%$ planning success with the base objective and $83.0\%$ when proportional task-distance supervision is added (Table~\ref{tab:direct_adaptation}).
Each condition uses one training seed.

\begin{table}[htbp]
    \centering
    \begin{tabular}{lc}
        \toprule
        Objective & Planning success (\%) \\
        \midrule
        $\mathcal{L}_{\mathrm{base}}$ & $34.3$ \\
        $\mathcal{L}_{\mathrm{base}}+3\mathcal{L}_{\mathrm{geo}}$ & $83.0$ \\
        \bottomrule
    \end{tabular}
    \caption{Direct adaptation from the frozen epoch-2 visual checkpoint for $2{,}000$ updates. CEM evaluates the same $300$ tasks.}
    \label{tab:direct_adaptation}
\end{table}

Figure~\ref{fig:training}d shows a separate adaptation run without the initial predictor-only stage.
Planning success reaches $91.3\%$ after $3{,}500$ updates.
Median position-probe error is $0.587$\,px before adaptation and $0.583$\,px after $2{,}500$ updates.
On the same test states, metric-consistency error decreases from $0.395$ to $0.170$.

The $300$ planning tasks are organized into ten groups
of $30$.
Repeated evaluation or variation across these groups
does not estimate variation across independently trained
world models.
\rev{The visual-training and longer adaptation curves}
likewise concern checkpoints along training runs rather
than independent replications of every point.

\subsection{Planning trajectories across visual checkpoints}
\label{app:abc_routes}

\begin{figure}[t]
    \centering
    \includegraphics[width=\linewidth]{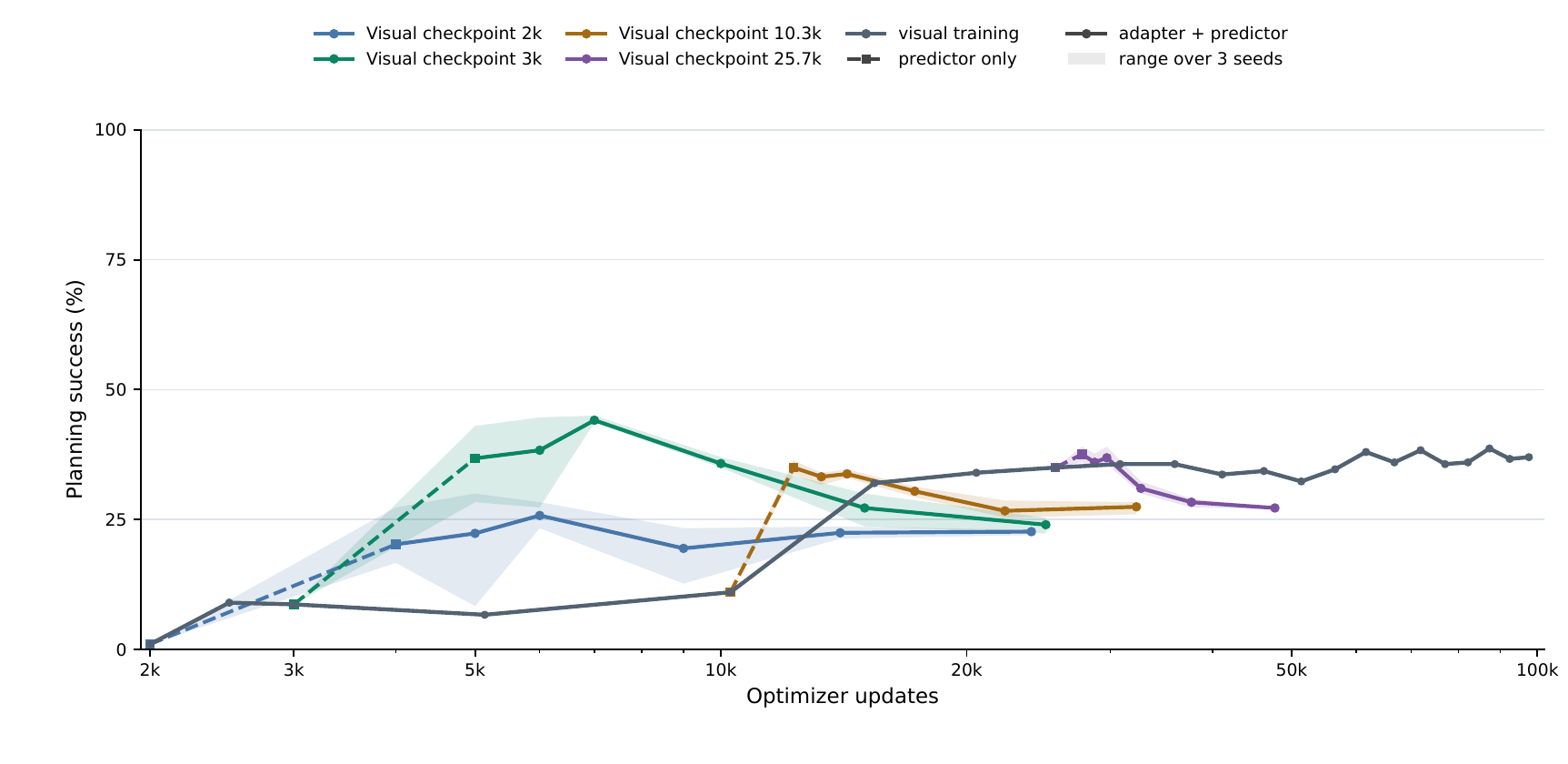}
    \caption{\textbf{Effectiveness of fine-tuning with increasing amounts of visual training.}  Colors identify the four visual checkpoints. The gray curve shows visual training; dashed segments show predictor-only training and solid segments show joint adapter and predictor training. After freezing, lines show means across three training seeds, with minimum--maximum bands. All evaluations use the same 300 tasks.}
    \label{fig:abc_base}
\end{figure}

\begin{figure}[t]
    \centering
    \includegraphics[width=\linewidth]{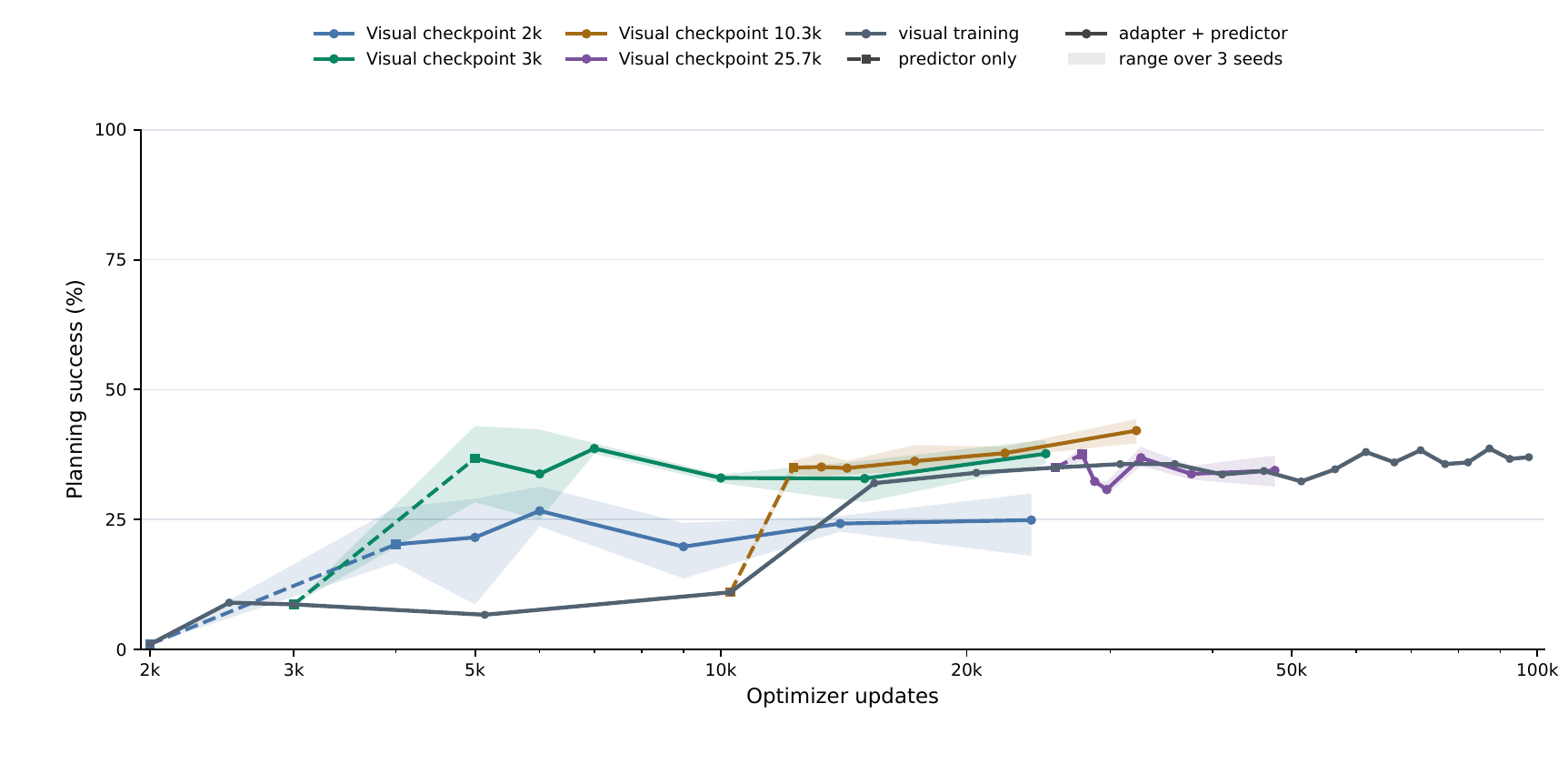}
    \caption{TwoRoom planning success with temporal straightening. \rev{Joint adapter and predictor training adds $\mathcal{L}_s$ to $\mathcal{L}_{\mathrm{base}}$. Colors, training stages, and uncertainty bands follow} Figure~\ref{fig:abc_base}. All evaluations use the same 300 tasks.}
    \label{fig:abc_straightening}
\end{figure}

Figures~\ref{fig:abc_base} and~\ref{fig:abc_straightening} extend the comparison in Figure~\ref{fig:abc_geo} to Base and temporal straightening across the same four visual checkpoints.

\subsection{Straightening-weight sensitivity with and without encoder freezing}
\label{app:straightening_architectures}

We compare full-model tuning with frozen-encoder adaptation across straightening weights on the same $300$ short TwoRoom tasks.
Every checkpoint is trained for $10{,}000$ adaptation updates and evaluated with a $16$\,px success radius.

\begin{figure}[htbp]
    \centering
    \includegraphics[width=\linewidth]{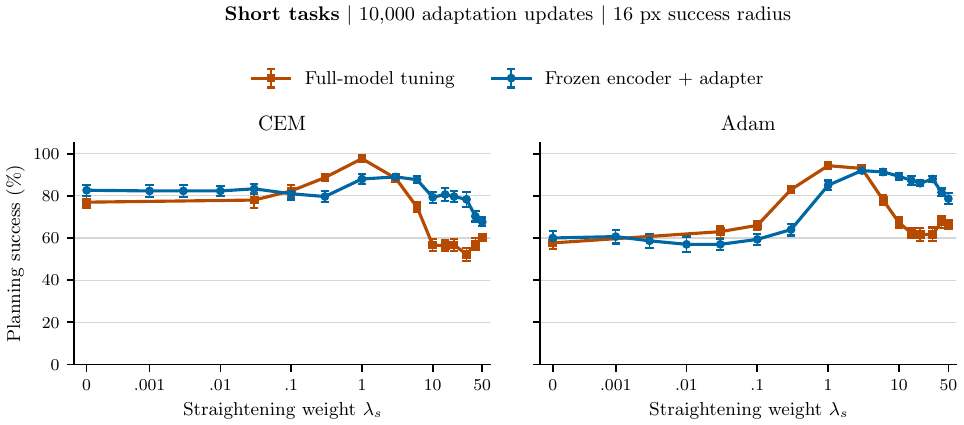}
    \caption{Straightening-weight sensitivity on short TwoRoom tasks. Full-model tuning updates the visual encoder, while frozen-encoder adaptation trains a residual adapter and predictive components. Each point corresponds to one trained model. Error bars show the standard error across ten groups of 30 evaluation tasks and therefore reflect task variation, not variation across training seeds.}
    \label{fig:straightening_architectures}
\end{figure}

Figure~\ref{fig:straightening_architectures} shows that frozen-encoder adaptation retains higher planning success at the largest tested straightening weights.
Preliminary end-to-end and adapter-based sweeps use different
optimization recipes, so they show that both parameterizations can
reach strong performance but do not support a matched comparison of
stability or final performance.

\section{Additional details on geometric objectives}
\label{app:objectives}

For a geometry batch $\mathcal{B}$, the fitted scale
minimizes
\begin{equation}
    Q_{\mathcal{B}}(\alpha)
    =
    \sum_{(i,j)\in\mathcal{B}}
    \left(\ell_{ij}-\alpha d^\star_{ij}\right)^2.
\end{equation}
Differentiating gives
\begin{equation}
    \frac{\partial Q_{\mathcal{B}}}{\partial\alpha}
    =
    2\alpha
    \sum_{(i,j)\in\mathcal{B}}(d^\star_{ij})^2
    -
    2\sum_{(i,j)\in\mathcal{B}}\ell_{ij}d^\star_{ij},
\end{equation}
yielding Equation~\eqref{eq:batch_scale} when the
denominator is positive.
The fitted value is then detached before evaluating
the geometric residuals.

The Huber penalty is
\begin{equation}
    h_\delta(e)
    =
    \begin{cases}
        \frac{1}{2}e^2,
        & |e|\leq\delta,\\[2pt]
        \delta\left(|e|-\frac{1}{2}\delta\right),
        & |e|>\delta,
    \end{cases}
    \qquad \delta=1.
\end{equation}
The scale is therefore an ordinary least-squares fit,
not the minimizer of this Huber objective.
Its closed form removes the need to tune a fixed
physical-to-latent scale, but does not remove the
geometric-loss weight or Huber threshold.

If every adapted latent is identical, then
$\ell_{ij}=0$, $\alpha_{\mathcal{B}}=0$, and the
geometric loss vanishes.
The proportional-distance objective alone \rev{thus does not prevent collapse.}

\clearpage
\begin{revblock}
\section{Additional experiments}
\label{app:new_results}

\subsection{Evaluation protocol}
\label{app:new_protocol}

Unless stated otherwise, the experiments in this section use the TwoRoom protocol of \secref{sec:setup}. The original task set is the set of $300$ tasks used in the main text. To check that our results do not depend on this particular set, we also draw a second set of $300$ tasks with the same protocol (goal $75$ actions ahead, $150$ actions, $3$\,px radius), stratified by $50$\,px bands of shortest-path distance, which also enables the per-distance analysis of \tabref{tab:budget}. Both sets give the same picture: Base and temporal ordering reach $27.3\%$ and $88.3\%$ on the second task set, compared with $27.4\%$ and $89.6\%$ on the original one (\tabref{tab:data_ablation}). Results are reported on the second task set unless stated otherwise. Numbers are means over three adapter training runs unless stated otherwise, and brackets give $95\%$ confidence intervals from a two-level bootstrap over tasks and runs.

\subsection{Other environments}
\label{app:other_envs}

\begin{table}[htbp]
    \centering
    \small
    \begin{tabular}{llrrl}
        \toprule
        Environment & Success criterion & Base (\%) & $\mathcal{L}_{\mathrm{order}}$ (\%) & Difference [95\% CI] \\
        \midrule
        TwoRoom & within 3\,px & 27.3 & 88.3 & +61.0 [+54.3, +67.7] \\
        Cube & within 4\,cm & 14.8 & 36.2 & +21.4 [+16.3, +26.7] \\
        Cube & within 2\,cm & 10.8 & 17.9 & +7.1 [+2.8, +11.3] \\
        \bottomrule
    \end{tabular}
    \caption{\textbf{Temporal ordering also improves planning on Cube.} Base objective versus temporal ordering trained on recorded trajectories only (no $A^*$ paths), on the same frozen visual encoder. TwoRoom: our encoder, second task set, goal $75$ actions ahead. Cube: published LeWorldModel encoder, goal $150$ actions ahead. Mean of three adapter runs; brackets: $95\%$ confidence interval on the difference.}
    \label{tab:other_envs}
\end{table}

\tabref{tab:other_envs} applies temporal ordering trained on recorded trajectories only to Cube, in which a robotic arm moves a cube toward a target position, using the published LeWorldModel encoder. Each window keeps nine states over $25$ actions, and all pairs $i<j$ are compared, with a goal $G$ taken $75$ to $150$ actions after the last state. Success improves by $21.4$ points within $4$\,cm and by $7.1$ points within $2$\,cm. On PushT, we have not observed an improvement so far; \secref{sec:limitations} discusses a likely reason.

\subsection{Training data: recorded trajectories and \texorpdfstring{$A^*$}{A*} paths}
\label{app:data_ablation}

\begin{table}[htbp]
    \centering
    \small
    \begin{tabular}{llrr}
        \toprule
        Objective & Training data & Original task set (\%) & Second task set (\%) \\
        \midrule
        Base & --- & 27.4 & 27.3 \\
        $\mathcal{L}_{\mathrm{order}}$ & recorded (main text) & 89.6 & 88.3 \\
        $\mathcal{L}_{\mathrm{order}}$ & $A^*$ only & 85.0 & 81.9 \\
        $\mathcal{L}_{\mathrm{order}}$, cosine penalty & recorded & 83.8 & 79.9 \\
        $\mathcal{L}_{\mathrm{s}}$ & recorded (main text) & 41.1 & 39.2 \\
        $\mathcal{L}_{\mathrm{s}}$ & $A^*$ only & 42.4 & 47.3 \\
        $\mathcal{L}_{\mathrm{s}}$, over the whole trajectory & recorded & 57.7 & 55.8 \\
        $\mathcal{L}_{\mathrm{s}}$, over the whole trajectory & $A^*$ only & 75.6 & 74.0 \\
        \bottomrule
    \end{tabular}
    \caption{\textbf{Temporal ordering does not need the $A^*$ paths.} Each objective trains the adapter and predictor on the same frozen encoder (epoch~2), using recorded trajectories (\appref{app:ordering_sampling}) or $A^*$ shortest paths computed on the map. $\mathcal{L}_{\mathrm{s}}$ is applied either locally, as in \citet{wang2026straightening}, on eight consecutive states (consecutive recorded frames, or states $12.8$\,px apart on $A^*$ paths), or over the whole trajectory, on nine states spread from the start of the window or path to its goal. On $A^*$ paths, $\mathcal{L}_{\mathrm{order}}$ compares two states at least $25$\,px apart with a goal $75$--$150$\,px after the first. The cosine row applies $1-\cos(y_j-y_i,\,y_G-y_j)$ to the triples of temporal ordering. Mean of three adapter runs.}
    \label{tab:data_ablation}
\end{table}

\tabref{tab:data_ablation} separates the effect of the objective from the information contained in the training data. On the same recorded trajectories, temporal ordering reaches $88.3\%$ and straightening $39.2\%$, a gap of $49.1$ points $[42.7, 55.3]$. Trained on $A^*$ paths only, temporal ordering reaches $81.9\%$. Straightening gains from these paths in both forms; applied locally, as in \citet{wang2026straightening} and in the main text, it reaches $47.3\%$ on $A^*$ paths against $39.2\%$ on recorded trajectories ($+8.1$ points $[2.6, 13.6]$); applied over the whole trajectory, $74.0\%$ against $55.8\%$. On recorded trajectories, both forms stay far below temporal ordering ($88.3\%$).

Applied locally, straightening compares consecutive steps only. Replacing the ranking penalty of temporal ordering by a cosine on the same triples, $1-\cos(y_j-y_i,\,y_G-y_j)$, gives $79.9\%$, $8.4$ points below the ranking penalty $[4.9, 12.3]$. Most of the gain over straightening therefore comes from comparing states with a distant goal; the ranking penalty adds the remaining $8$ points. \tabref{tab:ordering_variants} lists the window rules we compared before choosing these triples.

\begin{table}[htbp]
    \centering
    \small
    \begin{tabular}{lrrr}
        \toprule
        Windows used by $\mathcal{L}_{\mathrm{order}}$ & Original (\%) & Second (\%) & Error $>260$\,px (\%) \\
        \midrule
        Nine states, with $A^*$ paths & 89.8 & 87.3 & 26--32 \\
        Nine states & 91.6 & 88.7 & 56--58 \\
        Nine states, more trajectories & 90.3 & 86.0 & 52--59 \\
        One random pair and the last state & 88.4 & 86.2 & 59--62 \\
        Two states $2$--$14$ steps apart and the last state & 90.6 & 87.0 & 39--40 \\
        Nine states, plus the triple of the previous row & 88.1 & 86.0 & 38--41 \\
        \midrule
        Main text (same triple, final trajectories) & 89.6 & 88.3 & 39--45 \\
        \bottomrule
    \end{tabular}
    \caption{\textbf{Window rules compared before choosing the triple of the main text.} Nine states: each window keeps nine states, and all pairs $i<j<G$ are compared, with the last state as $G$. With $A^*$ paths: the same loss is also computed on $A^*$ shortest paths, and the two terms are summed. Rows 3--6 add recorded trajectories from an earlier collection, whose long trips were kept only if their $A^*$ length was at least $300$\,px. We chose the triple from these results, then reran it with the trajectories of \appref{app:ordering_sampling}, collected without $A^*$. Three further variants, which compare states of different trajectories with a shared goal, reached $75.9$--$85.2\%$ on the original task set and are not shown. Ordering error: pairs of \figref{fig:ordering_error_reshaping} beyond $260$\,px, range over three adapter runs. Success: mean of three adapter runs.}
    \label{tab:ordering_variants}
\end{table}

\subsection{Action budget and success radius}
\label{app:protocol_ablation}

\begin{table}[htbp]
    \centering
    \footnotesize
    \setlength{\tabcolsep}{3pt}
    \begin{tabular}{lrlccccc}
        \toprule
        Shortest path & Tasks & Direct trip & 25 actions & 50 actions & 75 actions & 100 actions & 150 actions \\
        \midrule
        0--50\,px & 66 & $\approx 14$ actions & 35.9 / 50.0 & 69.2 / 82.8 & 74.2 / 88.4 & 77.3 / 90.9 & 80.8 / 97.0 \\
        50--100\,px & 69 & $\approx 28$ actions & 3.9 / 11.6 & 22.2 / 76.8 & 30.9 / 90.3 & 31.9 / 96.1 & 33.3 / 98.1 \\
        100--150\,px & 69 & $\approx 36$ actions & 0.0 / 0.5 & 1.4 / 49.8 & 2.9 / 73.9 & 3.9 / 78.7 & 6.8 / 85.5 \\
        150--200\,px & 85 & $\approx 48$ actions & 0.0 / 0.0 & 0.0 / 29.0 & 0.4 / 56.9 & 0.4 / 68.6 & 1.2 / 77.6 \\
        200+\,px & 11 & $\approx 62$ actions & 0.0 / 0.0 & 0.0 / 6.1 & 0.0 / 42.4 & 0.0 / 63.6 & 0.0 / 75.8 \\
        \midrule
        All & 300 &  & 8.8 / 13.8 & 20.7 / 55.8 & 24.2 / 74.9 & 25.3 / 82.0 & 27.3 / 88.3 \\
        \bottomrule
    \end{tabular}
    \caption{\textbf{The gain does not depend on the generous action budget.} Success (\%) of the base objective / temporal ordering, by shortest-path distance between start and goal and by action budget. Success radius $3$\,px, second task set, mean of three adapter runs. Direct trip: median path length of the band divided by the agent's median speed ($3.3$\,px per action).}
    \label{tab:budget}
\end{table}

\begin{table}[htbp]
    \centering
    \small
    \begin{tabular}{lrrrrrr}
        \toprule
        Success radius & 1\,px & 2\,px & 3\,px & 5\,px & 8\,px & 16\,px \\
        \midrule
        Base & 19.1 & 25.3 & 27.3 & 29.2 & 29.6 & 29.9 \\
        $\mathcal{L}_{\mathrm{geo}}$ & 53.0 & 77.3 & 84.3 & 94.6 & 96.8 & 97.3 \\
        $\mathcal{L}_{\mathrm{order}}$ & 58.3 & 78.8 & 88.3 & 95.1 & 98.0 & 98.8 \\
        \bottomrule
    \end{tabular}
    \caption{\textbf{The gain holds for every success radius.} Success (\%) with $150$ actions, all distances, second task set, mean of three adapter runs.}
    \label{tab:radius}
\end{table}

\tabref{tab:budget} shows that the $150$-action budget is generous, $2.4$ to $11$ times the direct path length depending on the task, but it is not necessary for the improvement. For tasks longer than $100$\,px, Base remains below $7\%$ success regardless of the budget, while temporal ordering reaches at least $73.9\%$ on tasks of $100$--$150$\,px with $75$ actions or more. With a budget of less than twice the direct path length, the gap is already clear: $76.8\%$ versus $22.2\%$ with $50$ actions on tasks of $50$--$100$\,px. \tabref{tab:radius} shows that the gap persists from a $1$\,px radius ($58.3\%$ versus $19.1\%$) to a $16$\,px radius ($98.8\%$ versus $29.9\%$). Increasing the radius from $3$ to $16$\,px improves Base by only $2.6$ points, suggesting that its failures are not near misses. Reweighting the tasks to the natural distance distribution also preserves the improvement ($+72.1$ points).

\subsection{Loss weights}
\label{app:weights}

\begin{table}[htbp]
    \centering
    \small
    \begin{tabular}{lrrrr}
        \toprule
        Weight & 0.3 & 1 & 3 & 10 \\
        \midrule
        $\mathcal{L}_{\mathrm{s}}$ & 38.9 & 39.2 & 44.7 & 41.3 \\
        $\mathcal{L}_{\mathrm{geo}}$ & 75.8 & 66.3 & 84.3 & 85.7 \\
        $\mathcal{L}_{\mathrm{order}}$ & 69.7 & 88.9 & 88.3 & 81.6 \\
        \bottomrule
    \end{tabular}
    \caption{\textbf{Weight sweep: $\lambda=3$ is at or near the best value for $\mathcal{L}_{\mathrm{geo}}$ and $\mathcal{L}_{\mathrm{order}}$.} Success (\%) on the second task set for each regularization weight in $\{0.3, 1, 3, 10\}$, all other settings unchanged; mean of three adapter runs.}
    \label{tab:weights}
\end{table}

The weights used in the main text ($\lambda_{\mathrm{s}}=1$, $\lambda_{\mathrm{geo}}=3$, $\lambda_{\mathrm{order}}=3$) were selected through a small grid search and fixed before the experiments of \secref{sec:setup}. \tabref{tab:weights} sweeps each weight over $\{0.3, 1, 3, 10\}$. The main conclusion holds at every tested weight: both $\mathcal{L}_{\mathrm{geo}}$ and $\mathcal{L}_{\mathrm{order}}$ outperform straightening, and the worst result of either ($66.3\%$) remains above the best result of straightening ($44.7\%$). The weights used in the main text are also close to the best tested values: $\lambda_{\mathrm{order}}=3$ is $0.6$ points below the best tested value ($88.9\%$ at $\lambda_{\mathrm{order}}=1$), and $\lambda_{\mathrm{geo}}=3$ is $1.4$ points below. However, the ranking between $\mathcal{L}_{\mathrm{geo}}$ and $\mathcal{L}_{\mathrm{order}}$ depends on the weight, so we do not claim that one is consistently better than the other.

\subsection{Sufficiency test across visual checkpoints}
\label{app:stopping}

\begin{table}[htbp]
    \centering
    \small
    \begin{tabular}{lrr}
        \toprule
        Visual checkpoint (updates) & Position-decoding error (px) & $\mathcal{L}_{\mathrm{geo}}$ success (\%) \\
        \midrule
        2,000 & 1.46 & 12.1 \\
        2,500 & 1.09 & 33.1 \\
        3,000 & 0.545 & 78.3 \\
        5,138 (epoch 1) & 0.636 & 46.6 \\
        10,276 (epoch 2) & 0.661 & 88.1 \\
        15,414 (epoch 3) & 0.56 & 82.3 \\
        20,552 (epoch 4) & 0.49 & 74.6 \\
        25,690 (epoch 5) & 0.46 & 71.4 \\
        \bottomrule
    \end{tabular}
    \caption{\textbf{Visual checkpoints of the main text: crossing $1$\,px is not enough on its own.} The eight visual checkpoints we adapted. Median position-decoding error of the probe, and planning success after adaptation with $\mathcal{L}_{\mathrm{geo}}$ (original task set, mean of three adapter runs).}
    \label{tab:checkpoints}
\end{table}

\begin{table}[htbp]
    \centering
    \small
    \setlength{\tabcolsep}{3pt}
    \begin{tabular}{llrccc}
        \toprule
        Init. seed & Updates & Position-decoding error (px) & Base & $\mathcal{L}_{\mathrm{geo}}$ & $\mathcal{L}_{\mathrm{order}}$ (nine states) \\
        \midrule
        101 & 2,000 & 1.40 & 29.7 / 27.0 & 12.3 / 8.7 & 27.3 / 28.3 \\
        101 & 2,500 & 0.88 & 23.0 / 18.3 & 41.0 / 46.3 & 52.7 / 53.3 \\
        101 & 3,000 & 0.52 & 26.3 / 22.3 & 70.7 / 69.0 & 60.3 / 63.0 \\
        101 & 10,276 (epoch 2) & 0.68 & 28.7 / 30.7 & 64.7 / 64.0 & 91.0 / 88.3 \\
        102 & 2,000 & 1.22 & 17.7 / 18.3 & 19.7 / 12.7 & 39.3 / 39.0 \\
        102 & 2,500 & 0.64 & 27.3 / 24.7 & 41.7 / 38.3 & 75.7 / 75.7 \\
        102 & 3,000 & 0.64 & 27.7 / 28.7 & 81.3 / 78.3 & 86.0 / 80.3 \\
        102 & 10,276 (epoch 2) & 0.37 & 31.3 / 33.0 & 73.0 / 71.3 & 91.0 / 90.3 \\
        \bottomrule
    \end{tabular}
    \caption{\textbf{Two new visual encoders trained from scratch}, with different initialization seeds and the same data order; one adaptation run per checkpoint. Success (\%): original task set / second task set.}
    \label{tab:new_encoders}
\end{table}

\tabref{tab:checkpoints} reports all eight visual checkpoints we adapted for the main-text experiments. The checkpoints at $2{,}000$, $2{,}500$, and $3{,}000$ updates come from a second visual training run, and the epoch checkpoints from the run of \figref{fig:training}; \figref{fig:abc_geo} shows four of them ($2{,}000$ and $3{,}000$ updates, epochs~2 and~5). \tabref{tab:new_encoders} repeats the test on two visual encoders trained from scratch with different initialization seeds. On both, the probe first falls below $1$\,px at $2{,}500$ updates, when success after adaptation jumps, by $25$ to $38$ points from $2{,}000$ updates on the second task set, for both $\mathcal{L}_{\mathrm{geo}}$ and temporal ordering. However, $\mathcal{L}_{\mathrm{geo}}$ then reaches only $46.3\%$ and $38.3\%$, against $69.0\%$ and $78.3\%$ at $3{,}000$ updates; for seed 102, the probe error is $0.64$\,px at both checkpoints.

\subsection{Computational cost}
\label{app:compute}

\begin{table}[htbp]
    \centering
    \small
    \begin{tabular}{p{0.58\linewidth}lr}
        \toprule
        Pipeline & Time & Success (\%) \\
        \midrule
        Visual training to the first checkpoint below 1\,px (2,500 updates), then $\mathcal{L}_{\mathrm{order}}$ (nine states), probe measurements included & 20 min & 53--76 \\
        Visual training to epoch 2 (10,276 updates), then $\mathcal{L}_{\mathrm{order}}$ (nine states) & 53 min & 88--90 \\
        Visual training to epoch 10 (51,380 updates), no adaptation & 3 h 49 min & 33--35 \\
        \bottomrule
    \end{tabular}
    \caption{\textbf{Our pipeline is about $4.3$ times cheaper than continued visual training.} Wall-clock time on one RTX 5090, including start-up, visual training, feature caching and both adaptation stages; final evaluation excluded. Success range over the two visual encoders of \tabref{tab:new_encoders}, second task set.}
    \label{tab:compute}
\end{table}

We measured the end-to-end wall-clock time of our method on a single RTX 5090 (\tabref{tab:compute}). The adaptation itself is inexpensive. In both stages, the visual encoder is frozen: the first stage trains only the predictor with the base objective, while the second jointly trains the adapter and predictor with the additional geometric regularization. Because the image features are computed once and cached, adaptation updates never run the visual encoder, and the whole adaptation takes approximately $6.5$ minutes; temporal ordering on recorded trajectories requires no $A^*$ paths. One measurement of the position-decoding probe takes $2.1$\,s when the images are loaded once and kept in memory, after about $70$\,s of initial loading. The $53$-minute pipeline uses the predefined epoch-2 checkpoint; the cost of probe measurements is reported separately.

\end{revblock}

\end{document}